\documentclass[5p,times,twocolumn]{elsarticle}

\usepackage[T1]{fontenc}
\usepackage[utf8]{inputenc}
\usepackage{amsmath,amssymb}
\usepackage{graphicx}
\usepackage{booktabs}
\usepackage{multirow}
\usepackage{array}
\usepackage{xcolor}
\usepackage{algorithm}
\usepackage{algpseudocode}
\usepackage{tikz}
\usetikzlibrary{arrows.meta,positioning,calc,fit,backgrounds,shapes.geometric}
\usepackage[hidelinks]{hyperref}
\usepackage{siunitx}
\newcommand{\G}{\mathbb{G}}
\newcommand{\fbest}{f^{-}}
\newcommand{\fmed}{f^{+}}
\newcommand{\frs}{f^{\circ}}
\newcommand{\vect}[1]{\mathbf{#1}}
\newcommand{\Ens}[1]{\textsf{#1}}
\newcolumntype{L}[1]{>{\raggedright\arraybackslash}p{#1}}
\newcolumntype{C}[1]{>{\centering\arraybackslash}p{#1}}

\begin{document}

\begin{frontmatter}

\title{Synchronous Cooperation of Optimizers: A method-agnostic framework for hybridizing population-based optimization methods}

\author[riteh]{Sini\v{s}a Dru\v{z}eta\corref{cor1}}
\ead{sinisa.druzeta@riteh.uniri.hr}
\cortext[cor1]{Corresponding author.}
\affiliation[riteh]{organization={Faculty of Engineering, University of Rijeka},
            addressline={Vukovarska 58},
            postcode={51000},
            city={Rijeka},
            country={Croatia}}

\begin{abstract}
Most hybrid metaheuristics are tailored to specific optimization method combinations. In this paper we study Synchronous Cooperation of Optimizers (SynCO), a novel parameter-free scheme implemented as part of the Python library Indago, that combines complete, unmodified population-based optimizers: the members advance in lockstep, one iteration per cycle, and before each iteration the best solutions of the leading members replace the worst individuals of the trailing ones. Twenty ensembles built from Particle Swarm Optimization (PSO), Fireworks Algorithm (FWA), Artificial Bee Colony (ABC), Electromagnetic Field Optimization (EFO), Controlled Random Search (CRS), LSHADE and CMA-ES were evaluated on the 235 unconstrained bounded problems of IndagoBench25 benchmark suite, mostly derived from engineering design and simulation. At the full budget, 18 of the 20 ensembles outperformed the average of their members, and the best ensembles matched the strongest single method (LSHADE), while solving more problems. During part of the run, 17 ensembles were better than each of their members. SynCO also lifted the floor of performance: the share of runs ending worse than pure random search fell from 4.4\% for the members to 1.6\% for the ensembles, and 17 ensembles failed less often than each of their members. Although the ensembles start more slowly than their fastest member, after a tenth of the budget SynCO outperformed running the same members separately with equal budget shares in 10 of 13 ensembles, and after half of the budget the best ensemble was better than every single method. PSO, CMA-ES, FWA and LSHADE proved to be good members, whereas ABC weakened the ensembles it joined. Based on the conducted analyses, guidelines for composing efficient SynCO ensembles are given.
\end{abstract}


\end{frontmatter}

\section{Introduction}\label{sec:intro}

Population-based metaheuristics are the workhorses of continuous black-box optimization in engineering, where objective functions are frequently multimodal, non-smooth, noisy or computed by expensive numerical simulations. No optimizer can outperform all others over all problems~\cite{Wolpert1997}, and large benchmark studies confirm that the ranking of methods changes markedly from one problem class to another. In the recent IndagoBench25 study, even well-regarded methods performed worse than plain random search on some problems, while some otherwise weak methods proved to be specialists that are difficult to replace on particular problems~\cite{Ivic2025}. A practitioner facing a new problem, typically with a small evaluation budget and little knowledge of the problem landscape, therefore confronts the algorithm selection problem~\cite{Rice1976,Kerschke2019,Munoz2015} with very little information to resolve it.

Hybridization, i.e.\ the combination of two or more optimization methods into a single search procedure, is one of the most popular responses to this situation~\cite{Talbi2002,Raidl2006,Blum2011,BlumRoli2003}. Most published hybrids, however, are hand-crafted for a particular pair of methods: an operator of one method is grafted into the loop of another, the methods are executed in a fixed sequence, or a global method is coupled with a local refinement procedure~\cite{Krasnogor2005,Neri2012,Xin2012,Lozano2010}. Such designs do not transfer to other methods, add parameters that must be tuned, and contribute to the vast number of loosely motivated algorithm variants that the community has become increasingly critical of~\cite{Sorensen2015,Aranha2022}. More generic schemes, such as heterogeneous island models~\cite{Herrera2000,Alba2004,Izzo2012}, population-based algorithm portfolios~\cite{Peng2010,Tang2014}, multi-method search with a common population~\cite{Vrugt2007,Vrugt2009,LaTorre2011} and hyper-heuristics~\cite{Burke2013}, introduce design decisions of their own: migration topologies, intervals and policies, budget partitioning, credit assignment rules, or the decomposition of complete algorithms into operators that act on a shared population.

In this paper we study \emph{Synchronous Cooperation of Optimizers} (SynCO), a deliberately minimal, method-agnostic hybridization scheme. An ensemble of complete, unmodified population-based optimizers is advanced in lockstep, one native iteration of every member per cycle. Before each iteration, every member receives the best solutions found by those members that are currently ahead of it, and these solutions overwrite its worst individuals. Apart from this injection, each member keeps its own population, operators, parameters and adaptive state. SynCO has no tunable parameters, consumes no additional function evaluations for communication, and requires from a member only that it tolerates externally injected candidate solutions, a property shared, in principle, by virtually all population-based methods. SynCO is implemented in the open-source Python optimization library Indago, where any of its population-based methods can be combined into an ensemble with a single line of code.

The intended effect of SynCO is that the ensemble progresses at the pace of whichever member is currently fastest, while members that stagnate are pulled into the most promising region found so far. For a practitioner, this promises three benefits: a better result than with a method chosen without prior knowledge of the problem, fast progress when the budget is small or uncertain, and protection against the failures that every single method suffers on some problems. Synchronizing iterations also has a cost, because it decides, implicitly, how the evaluation budget is divided among the members. The aim of this paper is to quantify these benefits and costs on a large benchmark and to identify the methods that make good members. The main contributions are as follows:
\begin{itemize}
\item We formalize SynCO and discuss its properties, including the division of the budget implied by synchronizing iterations rather than evaluations (Section~\ref{sec:synco}).
\item We evaluate twenty SynCO ensembles built from seven methods, PSO, FWA, ABC, EFO, CRS, LSHADE and CMA-ES, on the 235 bounded continuous problems of IndagoBench25~\cite{Ivic2025}, most of which are derived from engineering design and simulation (Sections~\ref{sec:setup} and~\ref{sec:results}).
\item We quantify when and by how much the ensembles outperform their members, in the final score, after 10\% and 50\% of the budget, over the whole run and in the frequency of results worse than random search, and we compare SynCO with running the same methods separately on equal shares of the budget (Section~\ref{sec:results}).
\item We measure how adding each method to an ensemble changes its performance and derive guidelines for composing SynCO ensembles (Sections~\ref{sec:results} and~\ref{sec:discussion}).
\end{itemize}

\section{Related work}\label{sec:related}

\subsection{Taxonomies of hybrid metaheuristics}
Talbi~\cite{Talbi2002} classified hybrid metaheuristics by the level of coupling (low-level hybrids exchange an operator between methods, high-level hybrids keep the methods self-contained) and by the mode of execution (relay hybrids apply methods in sequence, teamwork hybrids run cooperating agents in parallel), and further as homogeneous or heterogeneous, global or partial, and general or specialist. Raidl~\cite{Raidl2006} unified this and related classifications by asking what is hybridized, at which level, in what order and under which control strategy (integrative or collaborative). Surveys of metaheuristics and their hybrids include~\cite{BlumRoli2003,Blum2011,Lozano2010}. In these terms, SynCO is a high-level, teamwork, heterogeneous, global and general hybrid with collaborative control: the members are complete optimizers that search the whole domain and interact only through the exchange of solutions.

\subsection{Method-specific hybrids}
Most hybrid algorithms are built for a particular combination of methods. Memetic algorithms, which couple a population-based global search with individual improvement procedures, are the best developed family~\cite{Krasnogor2005,Neri2012}, and combinations of Differential Evolution (DE) and Particle Swarm Optimization (PSO) alone have produced so many variants that a dedicated taxonomy was needed to organize them~\cite{Xin2012}. The design knowledge of such hybrids is tied to the internals of the combined methods and does not carry over to other pairs. Together with the continuing appearance of metaphor-based methods, the proliferation of ad hoc hybrids has been criticized for producing algorithms whose novelty and merit are difficult to assess~\cite{Sorensen2015,Aranha2022}.

\subsection{Cooperative search and island models}
Parallel cooperative search runs several search threads that exchange information during the search~\cite{Crainic2010,Alba2002}. Cooperating agents that share good partial solutions can solve hard problems disproportionately faster than independent agents~\cite{Clearwater1991}; asynchronous teams~\cite{Talukdar1998} let autonomous heuristics operate on shared populations, and Le~Bouthillier and Crainic~\cite{LeBouthillier2005} coordinated different metaheuristics through a central solution warehouse. Crainic and Toulouse~\cite{Crainic2010} classify such methods by the cardinality of search control, the synchronization of control and communication, and the differentiation of search strategies. In evolutionary computation the dominant cooperative paradigm is the island model, in which subpopulations evolve separately and exchange migrants according to a topology, an interval, a size and selection and replacement policies~\cite{Alba2002}. The synchronization, interval and size of the migration and the replacement policy determine how fast good solutions spread and how much diversity the islands keep~\cite{AlbaTroya2001,Skolicki2005,CantuPaz2001}. Heterogeneous island models assign different operators or parameter settings to the islands~\cite{Herrera2000,Alba2004}, and the generalized island model~\cite{Izzo2009,Izzo2012} of the pagmo/pygmo library~\cite{Biscani2020} runs completely different algorithms on different islands with asynchronous migration. SynCO is an extreme instance of this family: a fully connected heterogeneous archipelago with one island per method, synchronous migration after every iteration, migrants restricted to the island bests that improve on the receiver, best-for-worst replacement, and a single evaluation budget for the whole archipelago.

\subsection{Algorithm portfolios and multi-method search}
Algorithm portfolios run several algorithms on the same problem and distribute the computational resources among them to reduce the risk of a poor result~\cite{Huberman1997,Gomes2001}; how to allocate the resources is a central question of this line of research~\cite{Souravlias2021}. In population-based algorithm portfolios (PAP)~\cite{Peng2010}, the budget is divided among constituent algorithms with separate subpopulations that exchange promising individuals at regular intervals, and the constituents can be selected from an estimated performance matrix~\cite{Tang2014}. MultiEA~\cite{Yuen2016} runs its constituents without sharing information and assigns each next generation to the algorithm predicted to perform best, and dynamic algorithm selection switches between algorithms during a run~\cite{Vermetten2020}. A second family lets several algorithms generate offspring for a common population: AMALGAM~\cite{Vrugt2007,Vrugt2009} and the multiple offspring sampling framework (MOS)~\cite{LaTorre2011} adapt the share of offspring of each algorithm to its success. Ensembles of mutation strategies and parameter values in DE likewise retain successful constituents or give them more resources~\cite{Mallipeddi2011,Wu2016} (see~\cite{Wu2019} for a survey), and selection hyper-heuristics learn which low-level heuristic to apply at each decision point~\cite{Burke2013}.

\subsection{Positioning of SynCO}
Table~\ref{tab:related} summarizes how SynCO differs from the closest generic hybridization schemes. Schemes based on a common population or on operator selection require every algorithm to be expressed as an offspring generator. Portfolios and island models combine complete algorithms but require a budget split and, if they exchange solutions, a migration schedule. SynCO combines complete algorithms with an exchange schedule fixed by the natural unit of work of each member, its iteration, and thus has no design parameters beyond the choice of members. Its only requirement, that a member accepts solutions it did not generate itself, is met by population-based methods almost by construction; even CMA-ES, whose update relies on the sampling distribution, can absorb external solutions if their mutation steps are suitably bounded~\cite{Hansen2011}. The price of this simplicity is that the distribution of the budget among the members is not chosen but implied by their iteration costs and, unlike in adaptive portfolios and ensembles, does not respond to their success.

\begin{table*}[t]
\caption{Generic schemes for combining optimization methods, compared with SynCO.}
\label{tab:related}
\centering\footnotesize
%\begin{tabular}{@{}L{3.6cm}L{2.7cm}L{2.3cm}L{2.5cm}L{2.5cm}L{2.6cm}@{}}
\begin{tabular}{@{}L{4.8cm}L{2.4cm}L{2.2cm}L{2.2cm}L{2.2cm}L{2.4cm}@{}}
\toprule
Hybridization scheme & Unit combined & Information shared & Exchange schedule & Budget allocation & Additional design choices \\
\midrule
Heterogeneous island models~\cite{Herrera2000,Alba2004,Izzo2012} & complete algorithms & migrants & periodic & per island & topology, interval, size, policies \\
PAP~\cite{Peng2010,Tang2014} & complete algorithms & migrants & periodic & divided & interval, size, constituents \\
MultiEA~\cite{Yuen2016} & complete algorithms & none & none & predictive, per generation & performance predictor \\
Dynamic algorithm selection~\cite{Vermetten2020} & complete algorithms in sequence & search state & at switching points & per phase & switching policy, warm start \\
AMALGAM~\cite{Vrugt2007,Vrugt2009}, MOS~\cite{LaTorre2011} & offspring generators & common population & every generation & adaptive & credit assignment \\
Selection hyper-heuristics~\cite{Burke2013} & low-level heuristics & incumbent solution(s) & every decision point & learned & selection, acceptance \\
SynCO & complete algorithms & member bests & every iteration (lockstep) & implicit, by iteration cost & none \\
\bottomrule
\end{tabular}
\end{table*}

\section{Synchronous cooperation of optimizers}\label{sec:synco}

\subsection{Problem statement and notation}
We consider bound continuous minimization problems
\begin{equation}
\min_{\vect{x}\in\Omega} f(\vect{x}), \qquad \Omega=\{\vect{x}\in\mathbb{R}^{D} : \vect{x}_{\mathrm{lb}}\le\vect{x}\le\vect{x}_{\mathrm{ub}}\},
\end{equation}
solved under a budget of $B$ objective function evaluations. A SynCO ensemble consists of $K\ge2$ member optimizers $O_1,\dots,O_K$. Each member $O_k$ maintains an internal state composed of a population $P_k$ of evaluated candidate solutions and of any auxiliary memory the method needs (velocities, archives, covariance matrices, etc.). One native iteration of $O_k$ updates this state with the method's own operators and consumes $e_k$ evaluations, where $e_k$ may vary between iterations. We denote by $\vect{b}_k$ the best solution that $O_k$ has evaluated itself (solutions injected into its population do not count) and by $\vect{b}^{*}=\arg\min_{k}f(\vect{b}_k)$ the best solution of the ensemble. Solutions are compared by their objective values; in the Indago implementation the same ordering also covers constrained and multi-objective problems through feasibility-first ranking of candidates.

\subsection{Algorithm}
\begin{figure}[t]
\centering
\begin{tikzpicture}[
  font=\footnotesize,
  box/.style={draw, rounded corners=2pt, align=center, minimum height=6.5mm, inner sep=2.5pt, fill=white},
  mem/.style={box, minimum width=17mm, text width=17mm},
  inj/.style={box, fill=orange!12, minimum width=17mm, text width=17mm},
  wide/.style={box, text width=66mm},
  dec/.style={draw, diamond, aspect=2.6, align=center, inner sep=1pt, fill=white},
  arr/.style={-{Stealth[length=2mm]}, thick},
  node distance=4mm and 4mm]
\node[wide, fill=gray!10] (init) {Initialize members $O_1,\dots,O_K$ (own populations, operators and parameters);\\ each member performs its first iteration};
\node[wide, fill=blue!8, below=of init] (pool) {Exchange: collect member bests $\vect{b}_1,\dots,\vect{b}_K$;\; update $\vect{b}^{*}$ and the evaluation count $E$};
\node[dec, below=4mm of pool] (stop) {$E\ge B$?};
\node[box, right=5mm of stop, fill=gray!10] (ret) {return $\vect{b}^{*}$};
\node[inj, below=9mm of stop, xshift=-24mm] (i1) {inject $I_1$ into worst of $P_1$};
\node[inj, below=9mm of stop] (i2) {inject $I_2$ into worst of $P_2$};
\node[inj, below=9mm of stop, xshift=24mm] (iK) {inject $I_K$ into worst of $P_K$};
\node[mem, below=of i1] (o1) {one iteration of $O_1$};
\node[mem, below=of i2] (o2) {one iteration of $O_2$};
\node[mem, below=of iK] (oK) {one iteration of $O_K$};
\node at ($(o2)!0.5!(oK)$) {$\cdots$};
\node at ($(i2)!0.5!(iK)$) {$\cdots$};
\node[wide, below=5mm of o2, fill=gray!10] (bar) {all members have completed iteration $t$};
\draw[arr] (init) -- (pool);
\draw[arr] (pool) -- (stop);
\draw[arr] (stop) -- node[above]{yes} (ret);
\coordinate (split) at ($(stop.south)+(0,-3mm)$);
\draw[thick] (stop.south) -- node[right, pos=0.4]{no} (split);
\draw[arr] (split) -| (i1.north);
\draw[arr] (split) -- (i2.north);
\draw[arr] (split) -| (iK.north);
\draw[arr] (i1) -- (o1); \draw[arr] (i2) -- (o2); \draw[arr] (iK) -- (oK);
\draw[arr] (o1.south) -- (o1.south |- bar.north);
\draw[arr] (o2.south) -- (bar.north);
\draw[arr] (oK.south) -- (oK.south |- bar.north);
\draw[arr] (bar.west) -- ++(-3.5mm,0) |- (pool.west);
\end{tikzpicture}
\caption{Flowchart of SynCO operation (with fixed evaluation budget $B$). The ensemble members advance in lockstep. Before each native iteration, member $O_k$ receives the injection set $I_k$, i.e.\ the bests of all other members that were ahead of it at the end of the previous cycle (Eq.~\eqref{eq:injection}), which overwrite its worst individuals. Apart from this injection, every ensemble member runs its own, unmodified algorithm.}
\label{fig:flowchart}
\end{figure}
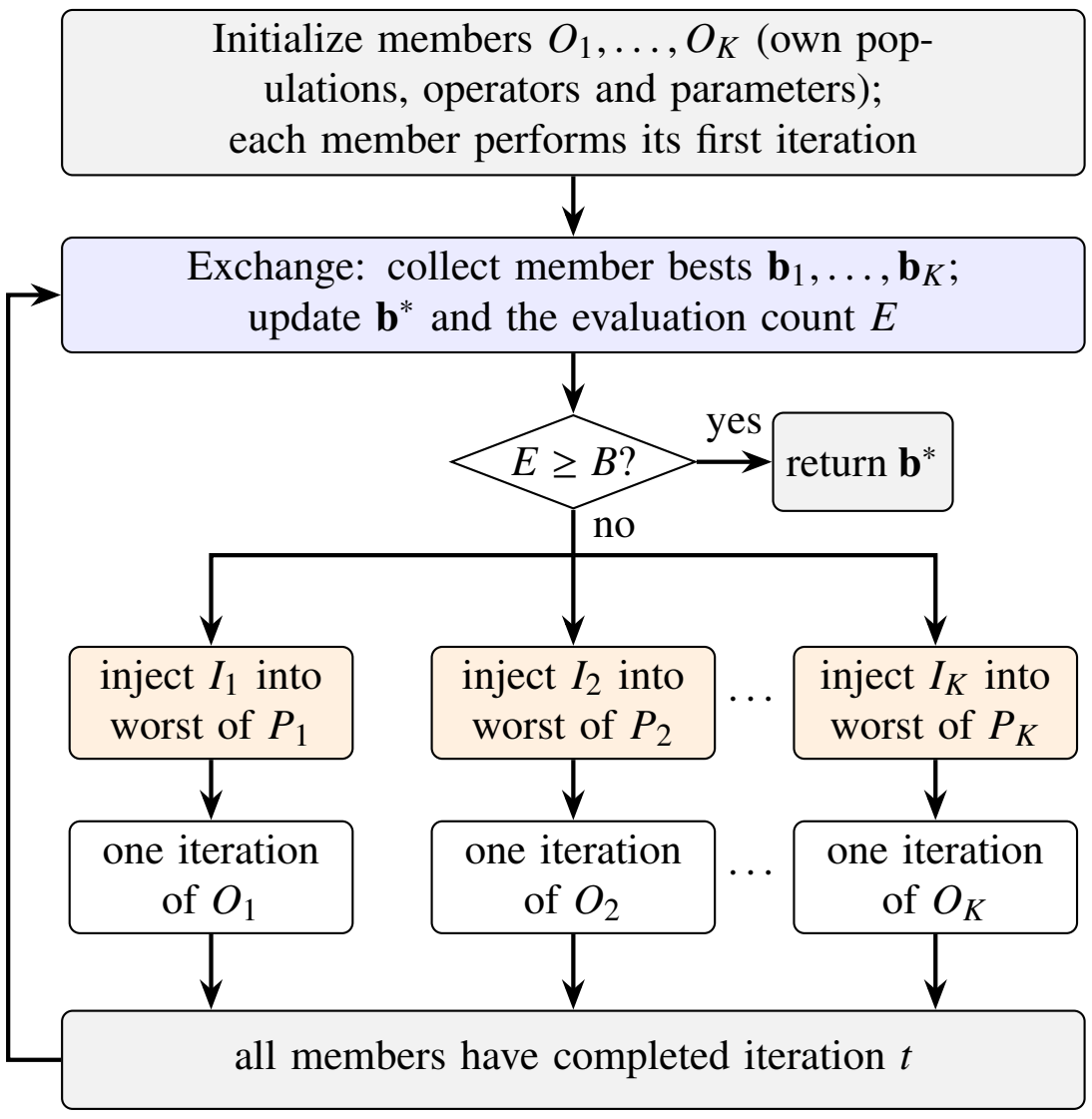

SynCO advances the members in lockstep cycles (Algorithm~\ref{alg:synco}, Fig.~\ref{fig:flowchart}). In the first cycle each member initializes its population and performs one iteration, exactly as it would when run alone. In every subsequent cycle $t$, each member first assembles its injection set
\begin{equation}
I_k^{(t)}=\left\{\vect{b}_j^{(t-1)} : j\in\{1,\dots,K\},\; f\big(\vect{b}_j^{(t-1)}\big)<f\big(\vect{b}_k^{(t-1)}\big)\right\},
\label{eq:injection}
\end{equation}
which contains the bests of all other members that were ahead of $O_k$ at the end of the previous cycle. If $I_k^{(t)}$ is not empty, the $|I_k^{(t)}|$ worst individuals of $P_k$ are overwritten with copies of the solutions in $I_k^{(t)}$, including their already known objective values, after which $O_k$ performs one native iteration. Once all members have completed their iterations, the ensemble best is updated and the stopping criterion is checked. Because injection sets are formed from the bests of the previous cycle, the order in which members are executed within a cycle does not influence the information they receive, and the members of one cycle could equally well be executed in parallel.

\begin{algorithm}[t]
\caption{Synchronous cooperation of optimizers (SynCO)}\label{alg:synco}
\small
\begin{algorithmic}[1]
\Require members $O_1,\dots,O_K$; objective $f$; budget $B$
\State initialize every member $O_k$ and perform its first iteration (cycle 0)
\State $E\gets{}$evaluations used; \; $\vect{b}_k\gets{}$best solution evaluated by $O_k$
\While{$E<B$} \Comment{cycles $t=1,2,\dots$}
  \State $\mathcal{B}\gets\{\vect{b}_1,\dots,\vect{b}_K\}$ \Comment{bests of the previous cycle}
  \For{$k=1,\dots,K$}
    \State $I_k\gets\{\vect{b}\in\mathcal{B} : f(\vect{b})<f(\vect{b}_k)\}$
    \State overwrite the $|I_k|$ worst individuals of $P_k$ with copies of $I_k$
    \State perform one native iteration of $O_k$; \; $E\gets E+e_k$
    \State update $\vect{b}_k$ from the solutions evaluated by $O_k$
  \EndFor
\EndWhile
\State \Return $\vect{b}^{*}=\arg\min_k f(\vect{b}_k)$
\end{algorithmic}
\end{algorithm}

\subsection{Properties}\label{sec:properties}
\paragraph{Minimal interface} A member only has to expose its population for overwriting and to be resumable for a single iteration. No operator of a member is modified, no parameter is shared, and members do not need to know which other methods are in the ensemble; the choice of members (and of their own parameters) is the only design decision. The methods differ in how an injected solution enters their dynamics (Table~\ref{tab:members}): in most of them it becomes the best individual of the population, which their operators use to guide the search, for instance as a candidate $p$-best solution in LSHADE, as the firework that produces the most sparks in FWA, or through the update of the mean and the covariance matrix in CMA-ES. Injected solutions carry their objective values, so the exchange consumes no evaluations, and every member best, and hence the ensemble best, cannot ever increase in fitness $f$ due to the solution injection.

\paragraph{Relay of leadership} The member that holds the ensemble best receives an empty injection set, so its search is not perturbed while it leads. When another member improves on it, the lead passes to that member, and the former leader receives the new best in the next cycle. A trailing member receives the bests of the members ahead of it in every cycle until it finds an equally good or better solution itself. The ensemble best thus advances at least as fast as the current leader, and members that stagnate are repeatedly pulled into the most promising region found so far. Because different methods fail on different problems, this relay is also what protects the ensemble against the failures of its individual members.

\paragraph{Implicit allocation of the budget}
SynCO synchronizes iterations, not evaluations. If member $k$ uses $n_k^{0}$ evaluations for initialization and $e_k$ evaluations per iteration, then after $T$ cycles it has consumed $E_k(T)=n_k^{0}+T e_k$ evaluations, and its share of the budget is
\begin{equation}
s_k=\frac{E_k(T)}{\sum_{j=1}^{K}E_j(T)}\;\xrightarrow{\;T\to\infty\;}\;\frac{e_k}{\sum_{j=1}^{K}e_j}.
\label{eq:share}
\end{equation}
Methods that evaluate a whole population per iteration (PSO, FWA, ABC, LSHADE, CMA-ES) therefore receive most of the budget, while steady-state methods that evaluate one or two new solutions per iteration (EFO, CRS) receive only a small fraction of it, even though they advance by one iteration per cycle like all other members (Table~\ref{tab:members}). In \Ens{CMA-ES+CRS+EFO} SynCO ensemble and $D=10$, for instance, CMA-ES evaluates 10 solutions per iteration, CRS one or two and EFO one, so that CMA-ES receives about 80\% of the evaluations, CRS about 12\% and EFO about 8\%, with CMA-ES using even more after a restart with a larger population. 

Two consequences follow. First, the first cycle is completed only after every member has initialized its population, which takes $\sum_k n_k^{0}$ evaluations and delays the first result of the ensemble when the budget is small. Second, if member $k^{*}$, which needs $\tau$ iterations to reach a given quality when run alone, holds the ensemble best throughout the run, it never receives injections, and the ensemble reaches that quality after $\tau$ cycles, i.e.\ after about $1/s_{k^{*}}$ times as many evaluations as $k^{*}$ alone. The cooperation pays off only if the exchange accelerates the search by more than this dilution factor, for example when the lead passes between members so that each phase of the search is driven by the member best suited to it, or when a member that fails on its own is rescued by the others.

\begin{table*}[t]
\caption{Ensemble member methods and their evaluation costs; $n$ is the population size, $D$ the dimension, $e_k$ the number of evaluations per iteration. Parameter values are those of the IndagoBench25 study~\cite{Ivic2025} and the defaults of Indago.}
\label{tab:members}
\centering
\footnotesize
\setlength{\tabcolsep}{4pt}
\begin{tabular*}{\textwidth}{@{\extracolsep{\fill}}llllll}
\toprule
Method & $n$ & Initialization & $e_k$ & Parameters & Injected solution replaces... \\
\midrule
PSO & $\max(10,D)$ & $n$ & $n$ & $w=0.72$, $c_1=c_2=1$ & the position of the worst particle and its $p$-best\\
FWA & $D$ & $n$ & $\approx 2\lfloor D/2\rfloor$ & $m_1=m_2=\lfloor D/2\rfloor$ & the worst firework \\
ABC & $\max(10,2D)$ & $n$ & $n$ & $t_{\mathrm{limit}}=nD/2$ & the worst food source \\
EFO & $\max(50,D)$ & $n$ & $1$ & $R=P_s=0.25$, $P_{\mathrm{f}}=0.075$, $N_{\mathrm{f}}=0.45$ & the worst particle \\
CRS & $10(D+1)$ & $n$ & $1$--$2$ & CRS2 with local mutation & the worst point \\
LSHADE & $\max(30,5D)\!\to\!4$ & $n_0$ & $n_t$ & $H=6$, $r_{\mathrm{arc}}=2.6$, $p=0.11$ & the worst individual \\
CMA-ES & $4+\lfloor 3\ln D\rfloor$ & $n_0$& $n$ & $\sigma_0=0.25$ (relative); BIPOP variant & the worst offspring~\cite{Hansen2011} \\
\bottomrule
\end{tabular*}
\end{table*}

\subsection{Implementation}\label{sec:implementation}
SynCO is implemented as an optimizer class of the Python library Indago 0.7.1 (\url{https://pypi.org/project/indago/}). The ensemble members are standard Indago optimizers that share the evaluation function, the design variables and their bounds, the initialization sampler and the progress measure of the ensemble. Each member is resumed for exactly one iteration per cycle, and a generic method of the optimizer base class overwrites the worst individuals of the member's population with the injected candidates. Budget-dependent schedules of the members, such as the linear population size reduction of LSHADE, are driven by the progress of the whole ensemble ($E/B$). The stopping criterion is evaluated after complete cycles, so the last cycle may exceed $B$; a run is scored by the best solution found up to the last cycle completed within $B$ evaluations.

\section{Experimental setup}\label{sec:setup}

\subsection{Benchmark problems}
All experiments use IndagoBench25~\cite{Ivic2025}, a suite of 235 bounded, continuous, unconstrained problems with $3\le D\le58$. It comprises 90 CEC 2014 functions~\cite{Liang2013} in $D\in\{10,20,50\}$ (CEC), 19 analytical engineering design problems with penalized constraints (AEP), 11 empirical regression (ER), 24 shortest path (SP), 15 ergodic coverage (EC), 18 packing (PP) and 24 ill-posed problems (IPP), and 34 simulation-based problems in which every evaluation runs an airfoil (AD, 5 problems), flow-fitting (FF, 8), water-network (HN, 8) or structural finite element model (SFD, 13). Each problem has a prescribed evaluation budget $B$, between 600 and 299520 evaluations.

\subsection{Performance metric}
Objective values of different problems are made comparable with the $\G$-metric of IndagoBench25~\cite{Ivic2025}, which uses random sampling as a statistical reference. Three reference values are defined for every problem: the best known objective value $\fbest$, the median $\fmed$ of the objective over uniformly random points in $\Omega$, and the median $\frs$ of the best values found by random search with the full budget $B$. With the linear grade $\rho(f)=(f-\fbest)/(\fmed-\fbest)$ and $\rho^{\circ}=\rho(\frs)$, the metric is
\begin{equation}
\G(f)=1-2\,\frac{\log\left(\rho(f)\,(\alpha-1)+1\right)}{\log\alpha},
\end{equation}
where $\alpha$ is chosen such that $\G(\frs)=0$~\cite{Ivic2025}. Hence $\G=1$ for the best known solution, $\G=0$ for the median result of random search with the full budget $B$, and $\G=-1$ for the median result of a single random guess. A result with $\G<0$ is worse than what random search achieves with the same budget; we call it a \emph{failure}. The reference value $\fbest$ is the best value found in any run of any method on the problem, including all runs conducted as part of this experimental analysis.

A run is evaluated after 10\%, 50\% and 100\% of the budget by $\G$ of the best objective value found up to the last iteration (for SynCO, the last cycle) completed within that number of evaluations, denoted $\G_{10}$, $\G_{50}$ and $\G_{100}$; all three use the same reference points, so that, for instance, $\G_{10}=0$ means that a tenth of the budget was enough to match random search with the full budget. The anytime score $\G_{\mathrm{any}}$ is the mean of $\G$ over the budget fractions 1\%, 2\%, \dots, 100\%, i.e.\ the normalized area under the convergence curve. Before a run has completed its first iteration, $\G$ is interpolated linearly between $-1$ at zero evaluations and its value after the first iteration.

\subsection{Methods, ensembles and runs}
The tested ensemble members are Particle Swarm Optimization (PSO)~\cite{Kennedy1995} with constant inertia weight~\cite{Shi1998}, the Fireworks Algorithm (FWA)~\cite{Tan2010}, Artificial Bee Colony (ABC)~\cite{Karaboga2007}, Electromagnetic Field Optimization (EFO)~\cite{Abedinpourshotorban2016}, Controlled Random Search in its CRS2 variant with local mutation~\cite{Price1977,Price1983,Kaelo2006}, LSHADE~\cite{Tanabe2014}, a Differential Evolution~\cite{Storn1997} algorithm with success-history parameter adaptation~\cite{Tanabe2013} and linear population size reduction, and the Covariance Matrix Adaptation Evolution Strategy (CMA-ES)~\cite{Hansen2001,Hansen2016} with BIPOP restarts~\cite{Auger2005,Hansen2009} (Table~\ref{tab:members}). Twenty ensembles were tested: seven pairs, eleven triplets and two quadruplets (Table~\ref{tab:overall}). Each ensemble was run 10 times on each of the 235 problems.

The members are compared with solo runs of the same implementations. CRS, FWA, ABC and CMA-ES were run solo (10 runs per problem) with Indago 0.7.1, which was also used for the ensembles. For solo PSO, EFO and LSHADE we use the IndagoBench25 reference results (100 to 1000 runs per problem)~\cite{Ivic2025}, obtained with Indago 0.5.4, which differs from Indago 0.7.1 only by a linear rescaling of the coordinates. To put methods with 10 and with 100 or more runs on the same footing, every per-problem statistic of PSO, EFO and LSHADE is computed as the expectation over all subsets of 10 runs.

\subsection{Statistical analysis}\label{sec:stats}
On each problem, a method or ensemble is represented by the median of its 10 runs. Across the problems we report the mean of these medians after 10\%, 50\% and 100\% of the budget ($\bar{\G}_{10}$, $\bar{\G}_{50}$, $\bar{\G}_{100}$) and of the anytime score ($\bar{\G}_{\mathrm{any}}$), the share of the runs that end in a failure, the number of problems on which the median run fails, and the number of problems considered as "solved", i.e.\ with a median $\G>0.9$.

Every ensemble is compared with three references. Its \emph{best member} is the member with the highest $\bar{\G}$ at the same budget fraction, chosen with hindsight over all problems or, for the analysis by problem family, within each family. Its \emph{average member}, the mean of the members' medians on each problem, is the expected result of a user who picks one of the members without prior knowledge of the problem. The \emph{equal-split portfolio} runs the members separately, each with $B/K$ evaluations, and returns the best of their results, which is what a user could do without SynCO. We estimate it from the solo runs, reading each member's convergence curve at $B/K$ (by linear interpolation between the percent points) and averaging the median of the best member result over 400 random combinations of 10 runs. This estimate assumes that a run with a smaller budget behaves like the beginning of a run with the full budget, which does not hold for methods whose search schedule depends on the budget; it is therefore computed only for the 13 ensembles without LSHADE, whose population size reduction is tied to its own budget.

Differences between an ensemble and a reference are tested with a two-sided paired permutation test of the mean difference over the 235 problems (20000 random sign changes of the per-problem differences), and the $p$-values are corrected for the twenty ensembles with the Holm method~\cite{Holm1979}. Before all tests and counts, $\G$ values are rounded to three decimals, so that differences below 0.001 count as ties. Because a mean can hide very different distributions, we also report on how many problems the ensemble is better and on how many it is worse than the reference.

\section{Results}\label{sec:results}

\begin{table}[t]
\caption{Performance of the 7 methods and the 20 SynCO ensembles on the 235 IndagoBench25 problems: mean of the per-problem median $\G$ after 10\%, 50\% and 100\% of the budget, mean anytime score, share of the runs that fail ($\G<0$, i.e.\ worse than random search) after 50\% and 100\% of the budget, number of problems on which the median run fails at the full budget, and number of problems solved (median $\G>0.9$). Methods and ensembles are ordered by $\bar{\G}_{100}$. Best values in bold.}
\label{tab:overall}
\centering\scriptsize
\setlength{\tabcolsep}{2.1pt}
\begin{tabular}{@{}lrrrrrrrr@{}}
\toprule
 & \multicolumn{4}{c}{Mean $\G$} & \multicolumn{2}{c}{Failed runs (\%)} & \multicolumn{2}{c}{Problems} \\
\cmidrule(lr){2-5}\cmidrule(lr){6-7}\cmidrule(l){8-9}
Method & $\bar{\G}_{10}$ & $\bar{\G}_{50}$ & $\bar{\G}_{100}$ & $\bar{\G}_{\mathrm{any}}$ & 50\% & 100\% & failed & solved \\
\midrule
\multicolumn{9}{@{}l}{\emph{Methods run alone}} \\
LSHADE & 0.197 & 0.645 & \textbf{0.790} & 0.562 & 2.0 & 0.9 & \textbf{0} & 115 \\
CMA-ES & 0.391 & 0.684 & 0.728 & 0.620 & 6.7 & 4.6 & 9 & 122 \\
CRS & 0.233 & 0.542 & 0.632 & 0.475 & 5.1 & 3.5 & 6 & 69 \\
PSO & \textbf{0.394} & 0.583 & 0.625 & 0.540 & 4.6 & 3.8 & 4 & 71 \\
EFO & 0.317 & 0.556 & 0.625 & 0.506 & 6.9 & 4.9 & 8 & 86 \\
ABC & 0.099 & 0.459 & 0.532 & 0.384 & 13.0 & 6.4 & 8 & 67 \\
FWA & 0.317 & 0.466 & 0.507 & 0.432 & 10.2 & 7.5 & 14 & 49 \\
\addlinespace[2pt]
\multicolumn{9}{@{}l}{\emph{SynCO ensembles}} \\
\Ens{LSHADE+CMA-ES+EFO} & 0.201 & 0.668 & 0.789 & 0.574 & 2.0 & 0.9 & \textbf{0} & 124 \\
\Ens{LSHADE+CMA-ES} & 0.215 & 0.674 & 0.786 & 0.581 & 2.3 & 0.9 & 1 & \textbf{127} \\
\Ens{PSO+LSHADE+CMA-ES} & 0.218 & 0.654 & 0.778 & 0.565 & 2.0 & 0.9 & 1 & 121 \\
\Ens{FWA+LSHADE} & 0.274 & 0.696 & 0.776 & 0.602 & 1.8 & 0.9 & 1 & 119 \\
\Ens{CMA-ES+CRS+EFO} & 0.389 & \textbf{0.733} & 0.775 & \textbf{0.647} & 2.3 & 1.6 & 2 & 126 \\
\Ens{PSO+LSHADE+FWA} & 0.251 & 0.673 & 0.768 & 0.582 & \textbf{1.2} & 0.5 & 1 & 110 \\
\Ens{PSO+LSHADE} & 0.226 & 0.642 & 0.766 & 0.559 & 1.4 & 0.6 & \textbf{0} & 104 \\
\Ens{PSO+CMA-ES+CRS} & 0.347 & 0.681 & 0.749 & 0.602 & 1.7 & 1.2 & 1 & 113 \\
\Ens{PSO+LSHADE+EFO+ABC} & 0.188 & 0.630 & 0.739 & 0.536 & 1.9 & \textbf{0.4} & 1 & 100 \\
\Ens{PSO+CMA-ES} & 0.388 & 0.680 & 0.738 & 0.612 & 3.0 & 2.0 & 3 & 112 \\
\Ens{FWA+CMA-ES+CRS} & 0.382 & 0.663 & 0.735 & 0.595 & 2.9 & 1.7 & 2 & 106 \\
\Ens{ABC+CMA-ES+EFO} & 0.298 & 0.630 & 0.728 & 0.561 & 2.2 & 1.1 & 1 & 108 \\
\Ens{PSO+FWA} & 0.380 & 0.599 & 0.656 & 0.551 & 2.5 & 1.7 & 4 & 75 \\
\Ens{PSO+FWA+ABC+CRS} & 0.272 & 0.563 & 0.654 & 0.498 & 2.9 & 1.1 & 1 & 76 \\
\Ens{PSO+CRS} & 0.342 & 0.595 & 0.646 & 0.534 & 3.5 & 2.3 & 2 & 72 \\
\Ens{PSO+ABC+CRS} & 0.246 & 0.556 & 0.646 & 0.488 & 3.1 & 1.1 & 1 & 72 \\
\Ens{PSO+FWA+ABC} & 0.302 & 0.560 & 0.638 & 0.503 & 3.9 & 1.9 & 2 & 76 \\
\Ens{FWA+ABC+CRS} & 0.257 & 0.518 & 0.592 & 0.458 & 6.2 & 3.7 & 4 & 69 \\
\Ens{CRS+ABC+EFO} & 0.106 & 0.494 & 0.581 & 0.412 & 7.1 & 3.4 & 3 & 66 \\
\Ens{CRS+ABC} & 0.084 & 0.481 & 0.579 & 0.401 & 8.2 & 3.8 & 2 & 67 \\
\bottomrule
\end{tabular}
\end{table}

\subsection{Overall performance}
Table~\ref{tab:overall} summarizes the results on all 235 benchmark problems. Among the methods run alone, LSHADE has the highest score at the full budget ($\bar{\G}_{100}=0.790$) and its median run fails on no problem. CMA-ES follows ($0.728$) and is the best single method after half of the budget and over the whole run ($\bar{\G}_{50}=0.684$, $\bar{\G}_{\mathrm{any}}=0.620$), but its median run fails on 9 problems. CRS, PSO and EFO score between 0.625 and 0.632, while ABC and FWA score 0.532 and 0.507.

The ensembles occupy most of the top of the ranking. Eleven of them score higher than every single method except LSHADE, and the two best, \Ens{LSHADE+CMA-ES+EFO} ($0.789$) and \Ens{LSHADE+CMA-ES} ($0.786$), are level with LSHADE while solving more problems (124 and 127, against 115 for LSHADE and 122 for CMA-ES). \Ens{CMA-ES+CRS+EFO} has the highest score of all after half of the budget ($0.733$) and the highest anytime score ($0.647$). On average, the twenty ensembles score higher than the seven methods after half of the budget (0.619 against 0.562), at the full budget (0.706 against 0.634) and over the whole run (0.543 against 0.503), but not after a tenth of the budget (0.268 against 0.278). They also fail far less often: between 0.4\% and 3.8\% of their runs end worse than random search, against 0.9\% to 7.5\% for the methods run alone, and their median run fails on at most 4 problems, against up to 14 (FWA).

\begin{table*}[t]
\caption{Ensembles compared with three references after 10\%, 50\% and 100\% of the budget: difference in mean $\G$ between the ensemble and its best member at the same budget fraction (named in the second column), the average of its members, and the equal-split portfolio, in which the members run separately with $B/K$ evaluations each (not estimated for ensembles with LSHADE, Section~\ref{sec:stats}). Positive values mean the ensemble is better; bold values mean the difference is significant after Holm correction (permutation test, 0.05).}
\label{tab:ensembles}
\centering\footnotesize
\setlength{\tabcolsep}{4pt}
%\begin{tabular}{@{}llrrrrrrrrr@{}}
\begin{tabular*}{\textwidth}{@{\extracolsep{\fill}}llrrrrrrrrr}
\toprule
 & & \multicolumn{3}{c}{vs best member} & \multicolumn{3}{c}{vs average member} & \multicolumn{3}{c}{vs equal-split portfolio} \\
\cmidrule(lr){3-5}\cmidrule(lr){6-8}\cmidrule(l){9-11}
Ensemble & Best member (10/50/100\%) & 10\% & 50\% & 100\% & 10\% & 50\% & 100\% & 10\% & 50\% & 100\% \\
\midrule
\Ens{LSHADE+CMA-ES+EFO} & CMA-ES~/~CMA-ES~/~LSHADE & \textbf{$-$0.189} & $-$0.017 & $-$0.002 & \textbf{$-$0.100} & \textbf{$+$0.040} & \textbf{$+$0.074} & -- & -- & -- \\
\Ens{LSHADE+CMA-ES} & CMA-ES~/~CMA-ES~/~LSHADE & \textbf{$-$0.176} & $-$0.010 & $-$0.004 & \textbf{$-$0.079} & $+$0.010 & \textbf{$+$0.027} & -- & -- & -- \\
\Ens{PSO+LSHADE+CMA-ES} & PSO~/~CMA-ES~/~LSHADE & \textbf{$-$0.176} & $-$0.030 & $-$0.012 & \textbf{$-$0.109} & $+$0.017 & \textbf{$+$0.064} & -- & -- & -- \\
\Ens{FWA+LSHADE} & FWA~/~LSHADE~/~LSHADE & \textbf{$-$0.043} & \textbf{$+$0.052} & $-$0.014 & $+$0.017 & \textbf{$+$0.141} & \textbf{$+$0.127} & -- & -- & -- \\
\Ens{CMA-ES+CRS+EFO} & CMA-ES~/~CMA-ES~/~CMA-ES & $-$0.002 & \textbf{$+$0.048} & \textbf{$+$0.047} & \textbf{$+$0.075} & \textbf{$+$0.139} & \textbf{$+$0.113} & \textbf{$+$0.148} & \textbf{$+$0.138} & \textbf{$+$0.058} \\
\Ens{PSO+LSHADE+FWA} & PSO~/~LSHADE~/~LSHADE & \textbf{$-$0.142} & $+$0.028 & $-$0.022 & \textbf{$-$0.051} & \textbf{$+$0.108} & \textbf{$+$0.127} & -- & -- & -- \\
\Ens{PSO+LSHADE} & PSO~/~LSHADE~/~LSHADE & \textbf{$-$0.168} & $-$0.003 & \textbf{$-$0.024} & \textbf{$-$0.069} & \textbf{$+$0.028} & \textbf{$+$0.059} & -- & -- & -- \\
\Ens{PSO+CMA-ES+CRS} & PSO~/~CMA-ES~/~CMA-ES & \textbf{$-$0.047} & $-$0.004 & $+$0.021 & $+$0.008 & \textbf{$+$0.077} & \textbf{$+$0.087} & \textbf{$+$0.071} & \textbf{$+$0.064} & \textbf{$+$0.029} \\
\Ens{PSO+LSHADE+EFO+ABC} & PSO~/~LSHADE~/~LSHADE & \textbf{$-$0.206} & $-$0.014 & \textbf{$-$0.051} & \textbf{$-$0.064} & \textbf{$+$0.070} & \textbf{$+$0.096} & -- & -- & -- \\
\Ens{PSO+CMA-ES} & PSO~/~CMA-ES~/~CMA-ES & $-$0.005 & $-$0.004 & $+$0.010 & $-$0.004 & \textbf{$+$0.046} & \textbf{$+$0.062} & \textbf{$+$0.042} & $+$0.010 & $-$0.001 \\
\Ens{FWA+CMA-ES+CRS} & CMA-ES~/~CMA-ES~/~CMA-ES & $-$0.009 & $-$0.022 & $+$0.007 & \textbf{$+$0.068} & \textbf{$+$0.098} & \textbf{$+$0.113} & \textbf{$+$0.104} & \textbf{$+$0.061} & $+$0.022 \\
\Ens{ABC+CMA-ES+EFO} & CMA-ES~/~CMA-ES~/~CMA-ES & \textbf{$-$0.093} & $-$0.055 & $-$0.001 & \textbf{$+$0.029} & \textbf{$+$0.064} & \textbf{$+$0.099} & \textbf{$+$0.059} & \textbf{$+$0.037} & $+$0.010 \\
\Ens{PSO+FWA} & PSO~/~PSO~/~PSO & $-$0.014 & $+$0.016 & \textbf{$+$0.031} & \textbf{$+$0.025} & \textbf{$+$0.075} & \textbf{$+$0.090} & \textbf{$+$0.024} & \textbf{$+$0.025} & \textbf{$+$0.016} \\
\Ens{PSO+FWA+ABC+CRS} & PSO~/~PSO~/~CRS & \textbf{$-$0.122} & $-$0.020 & $+$0.021 & $+$0.011 & \textbf{$+$0.051} & \textbf{$+$0.079} & \textbf{$+$0.035} & \textbf{$+$0.047} & \textbf{$+$0.034} \\
\Ens{PSO+CRS} & PSO~/~PSO~/~CRS & \textbf{$-$0.052} & $+$0.012 & $+$0.014 & \textbf{$+$0.028} & \textbf{$+$0.032} & \textbf{$+$0.018} & \textbf{$+$0.032} & \textbf{$+$0.022} & $-$0.014 \\
\Ens{PSO+ABC+CRS} & PSO~/~PSO~/~CRS & \textbf{$-$0.148} & $-$0.028 & $+$0.014 & $+$0.004 & \textbf{$+$0.028} & \textbf{$+$0.050} & $-$0.002 & \textbf{$+$0.022} & $+$0.002 \\
\Ens{PSO+FWA+ABC} & PSO~/~PSO~/~PSO & \textbf{$-$0.092} & $-$0.023 & $+$0.013 & \textbf{$+$0.032} & \textbf{$+$0.057} & \textbf{$+$0.083} & $+$0.011 & \textbf{$+$0.018} & $+$0.014 \\
\Ens{FWA+ABC+CRS} & FWA~/~CRS~/~CRS & \textbf{$-$0.060} & $-$0.025 & $-$0.041 & \textbf{$+$0.041} & \textbf{$+$0.029} & \textbf{$+$0.035} & \textbf{$+$0.070} & \textbf{$+$0.043} & $+$0.002 \\
\Ens{CRS+ABC+EFO} & EFO~/~EFO~/~CRS & \textbf{$-$0.211} & \textbf{$-$0.062} & $-$0.052 & \textbf{$-$0.110} & $-$0.025 & $-$0.016 & \textbf{$-$0.099} & $-$0.008 & \textbf{$-$0.048} \\
\Ens{CRS+ABC} & CRS~/~CRS~/~CRS & \textbf{$-$0.149} & \textbf{$-$0.061} & $-$0.054 & \textbf{$-$0.082} & $-$0.019 & $-$0.004 & \textbf{$-$0.047} & $-$0.012 & \textbf{$-$0.035} \\
\bottomrule
\end{tabular*}
\end{table*}

\begin{figure*}[t]
\centering
\includegraphics[width=\textwidth]{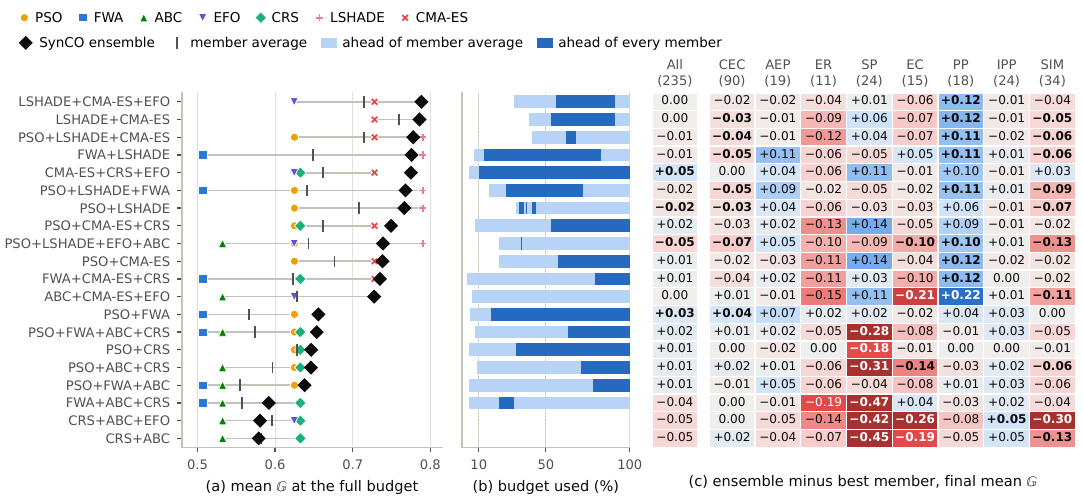}
\caption{Ensembles compared with their members. (a) Mean $\G$ at the full budget of every ensemble, of its members run alone and of their average. (b) Budget fractions at which the mean $\G$ of the ensemble exceeds the average of its members (light) and that of every member (dark). (c) Final mean $\G$ of the ensemble minus that of its best member, over all problems and by problem family, the best member being chosen for every column (SIM: simulation-based problems; number of problems in brackets); bold means the difference is significant after Holm correction (permutation test, 0.05). Order as in Table~\ref{tab:overall}.}
\label{fig:synergy}
\end{figure*}

\begin{figure*}[t]
\centering
\includegraphics[width=\textwidth]{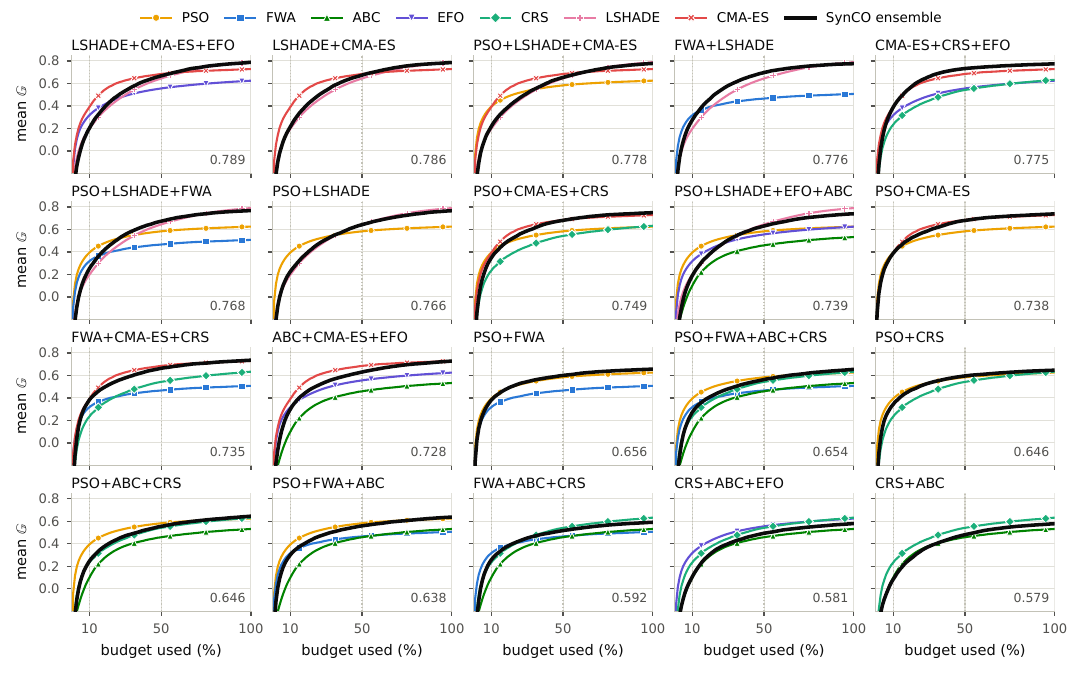}
\caption{Anytime behaviour: mean $\G$ over the 235 problems (median of 10 runs per problem) of every ensemble (black) and of its members run alone (colours) as a function of the budget used. Dotted lines mark 10\% and 50\% of the budget; the number in each panel is $\bar{\G}_{100}$ of the ensemble. Panels are ordered as in Table~\ref{tab:overall}.}
\label{fig:anytime}
\end{figure*}

\subsection{Ensembles versus their members}\label{sec:vs_members}
Fig.~\ref{fig:synergy} and Table~\ref{tab:ensembles} compare every ensemble with its members. The most consistent benefit concerns the average member, i.e.\ the result a user obtains by picking one of the members without prior knowledge (Fig.~\ref{fig:synergy}a). At the full budget, 18 of the 20 ensembles are better than their average member, all of them significantly and by up to 0.127 (\Ens{FWA+LSHADE} and \Ens{PSO+LSHADE+FWA}), and the mean difference over all twenty ensembles is 0.069; the two exceptions, \Ens{CRS+ABC} ($-0.004$) and \Ens{CRS+ABC+EFO} ($-0.016$), do not differ significantly from it. After half of the budget the picture is the same (18 ensembles better, 16 of them significantly; mean difference 0.053). Every ensemble is better than its worst member after 10\%, 50\% and 100\% of the budget, by 0.090 to 0.298 at the full budget.

Against the best member, which can only be identified with hindsight, the ensembles are on par on average. At the full budget, 9 ensembles have a higher and 11 a lower mean score; half of them are within 0.015 of their best member. \Ens{PSO+FWA} ($+0.031$ over PSO) and \Ens{CMA-ES+CRS+EFO} ($+0.047$ over CMA-ES) are significantly better, \Ens{PSO+LSHADE} ($-0.024$) and \Ens{PSO+LSHADE+EFO+ABC} ($-0.051$) significantly worse than LSHADE. \Ens{PSO+FWA} even matches its virtual best member, i.e.\ the better of PSO and FWA chosen separately for every problem ($+0.001$, $p=0.91$). \Ens{PSO+CMA-ES}, for example, is better than CMA-ES on average although it is worse on 121 problems and better on only 48, because its losses are small and its gains large (Section~\ref{sec:floor}).

An ensemble better than every one of its members shows true synergy, which depends on the stage of the run and on the type of problem. Over the whole benchmark (Fig.~\ref{fig:synergy}b), 17 ensembles are ahead of all of their members during part of the run and 9 of them still at the full budget. The synergy lasts longest for \Ens{CMA-ES+CRS+EFO} (from 11\% of the budget to the end, by up to 0.050), \Ens{PSO+FWA} (from 18\%) and \Ens{FWA+LSHADE} (from 14\% to 83\%), which also gains the most (up to 0.088); only \Ens{ABC+CMA-ES+EFO}, \Ens{CRS+ABC+EFO} and \Ens{CRS+ABC} never get ahead of all of their members. By problem family (Fig.~\ref{fig:synergy}c), the clearest synergy occurs on the packing problems, where 15 ensembles beat all of their members, 9 of them significantly (by 0.10 to 0.22). All eight ensembles with CMA-ES are also ahead of their members on the shortest path problems (by up to 0.14), 11 ensembles on the engineering design problems (by up to 0.11), and \Ens{PSO+FWA} on 7 of the 8 families. Synergy is rare on the families with the smallest budgets per variable, ER, EC and the simulation-based problems (SIM; median 400 to 500 evaluations per variable, against 1200 to 2600 for the others), on each of which only 2 of the 20 ensembles beat all of their members, because initialization and the division of the budget weigh most when the budget is small (Section~\ref{sec:properties}). It is also absent where one member is a specialist that the others cannot help: LSHADE on the CEC functions (the ensembles with LSHADE are behind it by 0.02 to 0.07, significantly in 6 of 7) and CRS on the shortest path problems when combined with ABC (Section~\ref{sec:members}).

\begin{figure*}[t]
\centering
\includegraphics[width=\textwidth]{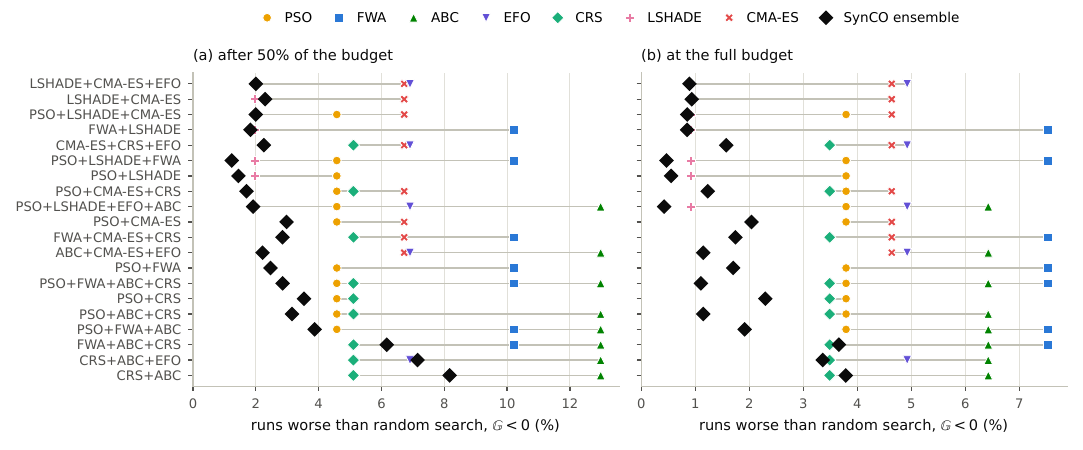}
\caption{Share of runs that end worse than random search ($\G<0$) for every ensemble (black diamonds) and its members run alone (coloured markers), after half of the budget (a) and at the full budget (b), averaged over the 235 problems.}
\label{fig:floor}
\end{figure*}

\subsection{Fast optimization}\label{sec:anytime}
Fig.~\ref{fig:anytime} shows how the mean $\G$ of every ensemble and of its members evolves with the budget used. In the first tenth of the budget, the ensembles trail their fastest member, which is PSO in 11 and CMA-ES in 5 of the 20 ensembles (Table~\ref{tab:ensembles}), but some come close to it: \Ens{CMA-ES+CRS+EFO}, \Ens{PSO+CMA-ES} and \Ens{FWA+CMA-ES+CRS} are within 0.01 of their fastest member after 10\% of the budget, and these three ensembles together with \Ens{PSO+FWA} are ahead of every single method except PSO and CMA-ES (0.380 to 0.389, against at most 0.317). At this point, 11 ensembles are already ahead of their average member (7 of them significantly). The eight ensembles that are significantly behind it all contain LSHADE or ABC, whose large initial populations and expensive iterations delay the first cycles (Section~\ref{sec:properties}).

From then on, the ensembles gain ground, and most of them get ahead of all of their members (Fig.~\ref{fig:synergy}b). \Ens{CMA-ES+CRS+EFO} reaches after 48\% of the budget the score that CMA-ES attains with the full budget, \Ens{FWA+LSHADE} is ahead of LSHADE from 3\% to 83\% of the budget, and \Ens{LSHADE+CMA-ES} leads both of its members between 54\% and 91\%. After half of the budget, \Ens{CMA-ES+CRS+EFO} ($0.733$) and \Ens{FWA+LSHADE} ($0.696$) are better than every single method (CMA-ES: $0.684$), and both are significantly better than their best member at that point (Table~\ref{tab:ensembles}). Over the whole run, \Ens{CMA-ES+CRS+EFO} has the highest anytime score of all (0.647, CMA-ES: 0.620), and \Ens{FWA+LSHADE} improves on the anytime score of LSHADE by 0.040.

The comparison with the equal-split portfolio (Table \ref{tab:ensembles}) shows that this speed comes from the cooperation and not merely from combining methods. Running the same members separately on equal shares of the budget is worse than SynCO in 10 of the 13 ensembles for which it can be estimated after 10\% of the budget (significantly in 9) and in 11 of 13 after half of the budget (significantly in 10), by up to 0.148 and 0.138 for \Ens{CMA-ES+CRS+EFO}. At the full budget, SynCO is still ahead in 9 of the 13 ensembles (significantly in 4); only \Ens{CRS+ABC} and \Ens{CRS+ABC+EFO} are significantly worse than the portfolio.

\begin{figure*}[t]
\centering
\includegraphics[width=\textwidth]{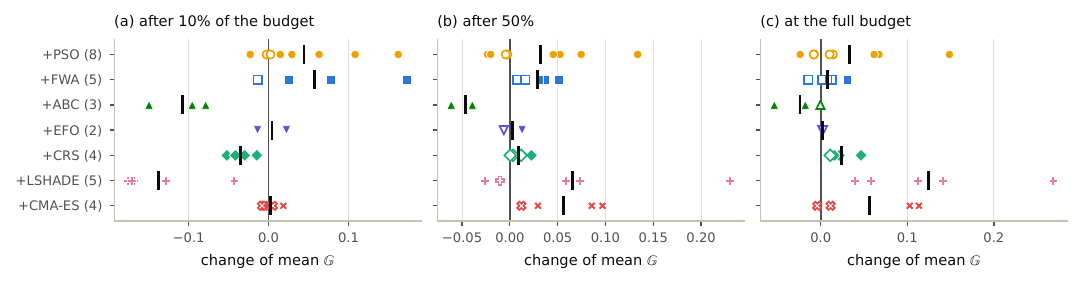}
\caption{Change of the mean $\G$ when a method is added to a team (a single method or a tested ensemble), after 10\% (a), 50\% (b) and 100\% (c) of the budget. One marker per pair, filled if significant (permutation test, 0.05); bars represent mean over the pairs (number of pairs in brackets).}
\label{fig:additions}
\end{figure*}

\subsection{Lifting the floor}\label{sec:floor}
The clearest benefit of SynCO is that it avoids failures, i.e.\ results worse than random search with the same budget (Fig.~\ref{fig:floor}). At the full budget, 17 of the 20 ensembles fail less often than each of their members; the remaining three are within 0.3 percentage points of their most reliable member. Averaged over the twenty ensembles, the share of failed runs drops from 4.4\% for the members to 1.6\% for the ensembles, and after half of the budget from 6.7\% to 3.1\%, when 14 ensembles fail less often than each of their members. Many ensembles reach a level that none of their members reaches alone: \Ens{PSO+ABC+CRS} and \Ens{PSO+FWA+ABC+CRS} fail in 1.1\% of their runs, whereas their most reliable member, CRS, fails in 3.5\%, and \Ens{PSO+LSHADE+EFO+ABC} fails in 0.4\% of its runs, less than half as often as LSHADE (0.9\%), the most reliable single method.

The floor is lifted because the members of an ensemble seldom fail on the same problems. Depending on the ensemble, at least one member has a failed median run on 4 to 23 problems, but all members fail together on at most 4. CMA-ES, for example, fails in 25.0\% of its runs on the shortest path problems and in 10.6\% on the packing problems, which together account for 72\% of its failed runs. On both families, every ensemble that contains CMA-ES is better than CMA-ES, by 0.11 to 0.32; \Ens{PSO+CMA-ES+CRS} fails in 1.2\% of its runs overall, against 4.6\% for CMA-ES. This is also where the gains over the best member reported in Section~\ref{sec:vs_members} come from. On the problems on which the median run of the best member fails, the ensembles are better than it by 0.12 to 0.79 on average, whereas on the other problems 14 of the 20 ensembles are slightly behind it (by 0.002 to 0.072).

\subsection{Which methods make good members}\label{sec:members}
Thirty-one pairs of tested configurations differ by exactly one method, e.g.\ PSO and \Ens{PSO+FWA}, or \Ens{PSO+LSHADE} and \Ens{PSO+LSHADE+CMA-ES}. Fig.~\ref{fig:additions} shows how adding each method to such a team changes its mean $\G$. Four methods are good members:
\begin{itemize}
\item PSO improves the teams it joins at every budget, on average by 0.044, 0.032 and 0.033 after 10\%, 50\% and 100\% of the budget. It helps most when the team has no fast member, e.g.\ by 0.162 after 10\% of the budget when added to \Ens{CRS+ABC}, and little or not at all when the team already contains CMA-ES or LSHADE ($-0.024$ to $+0.010$ at the full budget).
\item FWA, the weakest method run alone, speeds up the teams it joins (by 0.058 after 10\% and 0.029 after 50\% of the budget on average) and still adds 0.008 on average at the full budget. Its best firework produces the most sparks with the smallest amplitude, so FWA concentrates its search around the solutions injected by its partners.
\item CMA-ES is neutral at the start and improves the team by 0.056 on average after half of the budget and at the full budget, by up to 0.113 when added to PSO.
\item LSHADE brings the largest gains at the full budget (0.124 on average, up to 0.269 when added to FWA) but slows the start of every team (by 0.137 after 10\% of the budget on average), because its large initial population delays the first cycles and takes a large share of the early evaluations.
\end{itemize}
CRS improves the result at the full budget (0.024 on average) but slows the start ($-0.035$ after 10\% of the budget), EFO changes little at any budget, and ABC lowers the score at every budget ($-0.108$, $-0.047$ and $-0.024$ on average after 10\%, 50\% and 100\% of the budget). Adding any of the seven methods lowers the share of failed runs on average, most for LSHADE (by 3.2 percentage points) and PSO (2.0 points).

The members with cheap iterations, CRS and EFO, receive only a small share of the evaluations (Section~\ref{sec:properties}) and therefore act as helpers that refine the solutions of their partners rather than as equal partners. This prevents them from carrying the ensemble where they are the strongest method: on the shortest path problems, where CRS ($\bar{\G}_{100}=0.614$) is far better than ABC, FWA and EFO, the ensembles that combine CRS with ABC lose between 0.42 and 0.48 to CRS run alone, and between 0.28 and 0.31 when PSO is also present.

\section{Discussion}\label{sec:discussion}

\subsection{What SynCO offers}
The results show three benefits of SynCO and one cost. First, an ensemble is a better choice than a method picked without prior knowledge of the problem: at the full budget, 18 of 20 ensembles beat the average of their members (by 0.069 averaged over all 20 ensembles), and the best ensembles are level with the strongest single method, LSHADE, while solving more problems. True synergy, an ensemble better than all of its members, occurs in 17 ensembles during part of the run and is strongest where the members complement each other and the budget per variable is large, as on the packing problems. 

Second, SynCO lifts the floor: because the members of an ensemble seldom fail on the same problems and the relay of leadership pulls every member towards the best solution found by any of them (Section~\ref{sec:properties}), the share of failed runs drops from 4.4\% to 1.6\%, and 17 ensembles fail less often than all of their members. 

Third, SynCO makes good use of small budgets: after a tenth of the budget it is ahead of running the same members separately on equal shares of the budget in 10 of 13 ensembles, and after half of the budget in 11 of 13, when the best ensembles are ahead of every single method. Since the budget of a practical optimization task is rarely known in advance, this anytime behaviour is as relevant as the final score.

The cost is paid at the start: before the first cycle is completed, every member has to evaluate its initial population, and afterwards each member receives only its share of the evaluations. The ensembles therefore trail their fastest member in the first tenth of the budget, most when a member has a large initial population or expensive iterations, such as LSHADE and ABC. The premise that the ensemble progresses at the pace of its fastest member holds per cycle, not per evaluation; it pays off when the exchange of solutions accelerates the search by more than the members lose by sharing the budget, which is the case in most ensembles after the first tenth of the budget, except on the problems with the smallest budgets per variable.

\subsection{Guidelines for composing ensembles}
The results suggest the following rules:
\begin{enumerate}
\item \emph{Combine methods that fail on different problems.} Complementarity is what lifts the floor: most failed runs of CMA-ES occur on shortest path and packing problems, on which every ensemble with CMA-ES is better than CMA-ES by 0.11 to 0.32.
\item \emph{Include a fast member.} PSO or CMA-ES makes the ensemble competitive early in the run: the eight ensembles with the highest score after 10\% of the budget all contain one of them.
\item \emph{Add a strong finisher if the full budget will be used.} LSHADE raises the final score of every team it joins, by 0.124 on average, but slows the start; CMA-ES raises it by 0.056 on average without slowing the start.
\item \emph{Prefer members that exploit injected solutions.} FWA, the weakest method run alone, improves every team it joins at half of the budget, because it concentrates its search around the best solution it holds. CRS constributes similarly.
\item \emph{Avoid members that are unable to contribute.} ABC, whose iterations are expensive, lowers the score of every team it joins at 10\% and 50\% of the budget and never improves it at the full budget.
\item \emph{Do not rely on members with cheap iterations to carry the ensemble.} CRS and EFO receive only a small share of the evaluations; they help as refiners but cannot exploit their strength where they are the best method.
\end{enumerate}
For a user without prior knowledge of the problem, \Ens{LSHADE+CMA-ES} is a robust choice when the full budget is available: it is level with LSHADE at the end, solves the most problems and leads both of its members between 54\% and 91\% of the budget. When the budget is small or uncertain, \Ens{CMA-ES+CRS+EFO} is preferable: it is nearly as good as the fastest single method after a tenth of the budget and the best configuration after half of the budget and over the whole run.

\subsection{Limitations}
All conclusions rest on one benchmark of bounded continuous problems with $D\le58$ and prescribed budgets, on seven members with default parameters and on twenty ensembles chosen in advance; other members, parameter settings or combinations may behave differently. With ten runs per ensemble, comparisons on single problems are noisy, although all aggregated results are based on 235 problems. The equal-split portfolio was estimated from solo runs, which is not possible for members whose search schedule depends on their budget. Finally, we counted evaluations only; in a parallel implementation every cycle would be as slow as its slowest member.

\section{Conclusions}\label{sec:conclusion}
SynCO, an optimizaton method hybridization scheme without parameters of its own, combines complete, unmodified population-based optimizers by advancing them in lockstep and passing the best solutions of the leading members to the trailing ones before every iteration. On the 235 problems of IndagoBench25 testing suite, 18 of 20 ensembles built from 7 optimization methods outperformed the average of their members (by 0.069 in $\G$ on average over all 20 ensembles), and the best ensembles matched the strongest single method, LSHADE, while solving more problems. 17 ensembles were better than each of their members during part of the run, and on the packing problems 15 ensembles were better than all of their members at the full budget. The ensembles also lifted the floor of performance: the share of runs ending worse than random search fell from 4.4\% for the members to 1.6\% for the ensembles, and 17 ensembles failed less often than each of their members. 

These benefits have a price. Because every member must initialize its population and then receives only a share of the evaluations, the ensembles start more slowly than their fastest member solo, and rarely beat all of their members when the budget per variable is small. The notable exception is \Ens{CMA-ES+CRS+EFO}, which performed better than its every single member from the start, and after half of the budget it had already reached the final score of CMA-ES run alone.

Overall, PSO, CMA-ES, FWA, and LSHADE proved to be good SynCO ensemble members, CRS a useful helper and EFO mostly neutral, whereas ABC weakened the ensembles it joined. For a user without prior knowledge of the problem, \Ens{LSHADE+CMA-ES} is a robust choice when the full budget is available, and \Ens{CMA-ES+CRS+EFO} when the budget is small or uncertain. Other SynCO combinations may also show good performance on specific problems. The conducted analysis indicates that SynCO is generally a practical and economical alternative to trying several black-box optimization methods separately.

%\section*{CRediT authorship contribution statement}
%\textbf{Sini\v{s}a Dru\v{z}eta:} Conceptualization, Methodology, Software, Investigation, Validation, Writing.

%\section*{Declaration of competing interest}
%The author declares that they have no known competing financial interests or personal relationships that could have appeared to influence the work reported in this paper.

\section*{Declaration of generative AI and AI-assisted technologies in the paper preparation process}
During the preparation of this work the author used Anthropic Claude Opus 5.5 in order to analyze the benchmark results and draft the manuscript. After using this tool, the author reviewed and edited the content as needed and takes full responsibility for the content of the paper.

\section*{Data and code availability}
SynCO is part of the open-source Python library Indago (\url{https://github.com/indago-lab/indago}). The IndagoBench25 problem definitions, software and reference results are available at \url{https://osf.io/7r6jz}. 

%\section*{Acknowledgements}
%This research was supported by the University of Rijeka under the project uniri-iskusni-tehnic-23-52.

\bibliographystyle{elsarticle-num}
\bibliography{refs}

\end{document}